\pdfoutput=1
\documentclass[11pt]{article}

\usepackage{arxiv}
\usepackage[nameinlink]{cleveref}

\crefname{section}{Section}{Sections}
\Crefname{section}{Section}{Sections}
\crefname{table}{Table}{Tables}
\Crefname{table}{Table}{Tables}
\crefname{figure}{Figure}{Figures}
\Crefname{figure}{Figure}{Figures}
\crefname{appendix}{Appendix}{Appendices}
\Crefname{appendix}{Appendix}{Appendices}
\graphicspath{{Figures/}}

\title{The Glance Already Knows: Decode-Free Hidden-State Readout for Efficient GUI Grounding}
\shorttitle{Decode-Free Hidden-State Readout for Efficient GUI Grounding}

\author{%
  \textbf{Ziyu Lu}\textsuperscript{1,2} \quad
  \textbf{Tengjin Weng}\textsuperscript{1,2} \quad
  \textbf{Yiying Yang}\textsuperscript{1} \quad
  \textbf{Yuan Yao}\textsuperscript{1} \quad
  \textbf{Wenhao Jiang}\textsuperscript{1}\thanks{Corresponding author.} \\[6pt]
  \textsuperscript{1}Guangdong Laboratory of Artificial Intelligence and Digital Economy (SZ), Shenzhen, China \\
  \textsuperscript{2}Shenzhen University, Shenzhen, China
}
\date{}

\begin{document}

\maketitle

\begin{abstract}
GUI grounding maps a natural-language instruction to a click coordinate on a screenshot using a vision-language model (VLM). Standard pipelines prefill a high-resolution image and decode coordinate tokens autoregressively. We show that autoregressive decoding is unnecessary for an initial coarse localization: a small MLP probe reads a coarse target center directly from a single prefill hidden state of a frozen VLM at zero decode steps. Jointly predicting target size and uncertainty regularizes this position readout and provides post-hoc diagnostics without additional VLM calls; on Qwen2.5-VL-7B, a linear probe trails the MLP by under 2\,pp. Because small-batch decoding is memory-bound, eliminating Pass-1 decoding converts visual-token reductions into wall-clock speedups. Built on this readout, Fovea runs a three-pass cascade over a frozen backbone: a low-resolution glance localized directly by the probe, a native-resolution foveal crop, and an upscaled micro-zoom. On ScreenSpot-Pro with Qwen2.5-VL-7B, Fovea's accuracy tier reaches 53.1\% versus 28.5\% for the single-pass baseline while using 37\% fewer visual tokens, 30\% fewer TFLOPs, and running 1.24$\times$ faster; its two-pass fast tier runs 1.88$\times$ faster. Gains hold across three benchmarks on Qwen2.5-VL-7B and across five backbones on ScreenSpot-Pro.
\end{abstract}


\section{Introduction}
\label{sec:intro}

Language-model agents are beginning to operate real software by reading a screen, planning an action, and clicking. High-level planning improves with each generation of foundation models \citep{qwen25vl,uitars,qwen3vl}, yet visual execution remains fragile. GUI grounding, which maps an instruction to a target pixel on raw screenshots, frequently fails on professional desktop interfaces where targets are icons only a few dozen pixels wide \citep{seeclick,screenspotpro}. Every downstream action inherits the error rate of this step, and every step in an interactive loop pays its latency.

Grounding faces two coupled bottlenecks. First, squeezing a multi-megapixel display into a fixed visual-token budget blurs small icons and text. Second, emitting coordinates token by token is memory-bandwidth-bound at small batch sizes \citep{pope2022efficiently}, imposing a fixed per-call latency floor even when visual tokens are pruned \citep{fastv,sparsevlm,visionzip}. Many existing coarse-to-fine methods address resolution loss by cropping and re-querying, relying on autoregressive coordinate generation to guide subsequent passes and preventing token reductions from translating proportionally into wall-clock speedups \citep{iterativenarrowing,regionfocus,zoomclick}. Moreover, prior cascades rarely report end-to-end latency or total FLOPs.

Autoregressive decoding, however, is not where coarse spatial selection happens. By the end of prefill, the frozen backbone already encodes a rough target region, and subsequent coordinate generation primarily formats and refines it \citep{reprefill}. Reading a single hidden vector at the end of a low-resolution prefill with a lightweight MLP probe recovers a coarse target center at zero decode steps. Supervising target size and localization uncertainty alongside position further regularizes readout and yields diagnostics without additional VLM calls.

Whereas probing classifiers usually serve only as post-hoc analysis tools \citep{alain2016probes,belinkov2022probing}, Fovea deploys one inside an inference cascade (\cref{fig:pipeline}): a decode-free low-resolution glance, a native-resolution foveal crop around the predicted center, and an upscaled micro-zoom. On ScreenSpot-Pro with Qwen2.5-VL-7B, Fovea improves accuracy from 28.5\% to 53.1\% while cutting visual tokens by 37\%, reducing total TFLOPs by 30\%, and running 1.24$\times$ faster (1.88$\times$ in its two-pass fast tier). Accuracy-tier gains hold across three full benchmarks on the primary backbone and across five backbones on ScreenSpot-Pro. Our main contributions are threefold:
\begin{figure}[t]
	\centering
	\includegraphics[width=0.96\linewidth]{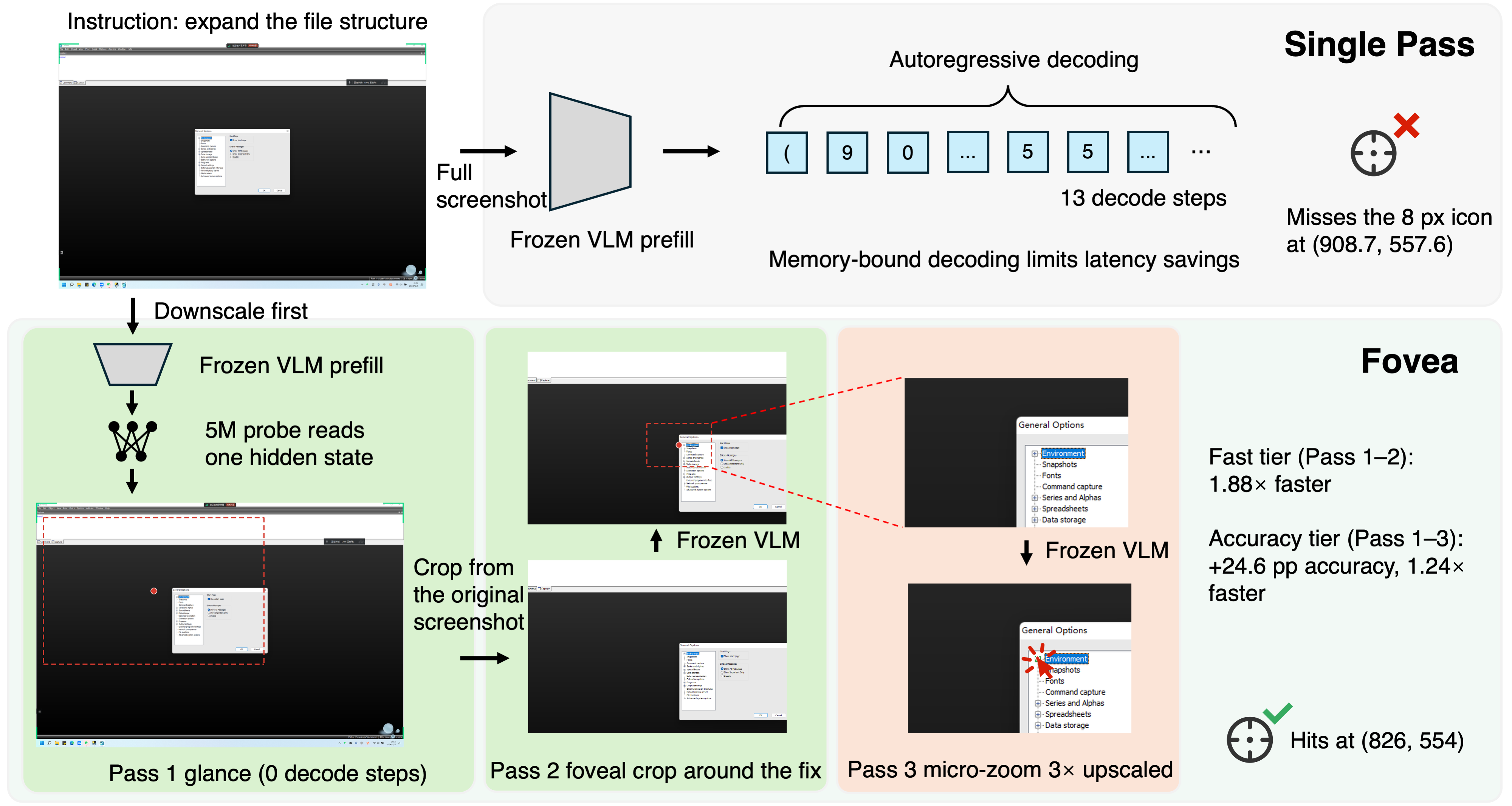}
	\caption{\textbf{Single-pass grounding versus Fovea on a real ScreenSpot-Pro instance (Qwen2.5-VL-7B).}
	Drawn from our per-sample records, both branches start from the same screenshot.
	The single pass encodes the entire screen under one budget, decodes a coordinate string token by token, and misses the 8\,px target.
	Fovea glances at low resolution, reads a coarse target center from one prefill hidden state without decoding, crops and zooms where needed, and hits.}
	\label{fig:pipeline}
\end{figure}
\begin{itemize}[noitemsep, topsep=2pt]
	\item \textbf{A lightweight decode-free readout primitive.} Building on evidence that prefill determines grounding targets \citep{reprefill}, we show that a small MLP probe reads coarse position from one prefill hidden state at zero decode steps. Joint size and uncertainty supervision reaches 72--87\% coarse recall across five frozen backbones.
	\item \textbf{A latency-positive foveated cascade.} Powered by this Pass-1 readout, Fovea lifts ScreenSpot-Pro accuracy by +24.6\,pp on Qwen2.5-VL-7B while simultaneously reducing visual tokens, total TFLOPs, and wall-clock latency relative to its own single-pass baseline under a complete cost ledger.
	\item \textbf{Mechanistic analyses and operating boundaries.} Through controlled ablations, we decompose multi-view context fusion failures, show that Pass-3 gains require pixel upscaling rather than spatial reframing, separate glance misses from in-crop recognition errors, and characterize operating boundaries on low-resolution screens and strong native-resolution baselines.
\end{itemize}

\section{Fovea: Decode-Free Foveated Grounding}
\label{sec:method}

Fovea (\cref{fig:pipeline}) runs a three-pass coarse-to-fine pipeline over a frozen VLM inspired by human active vision. Pass~1, the \emph{glance}, prefills a low-resolution view of the full screenshot, and a lightweight probe reads a coarse target center directly from one hidden state without autoregressive decoding. Pass~2, the \emph{foveal crop}, extracts the surrounding window from the original high-resolution screenshot and decodes a refined coordinate. Pass~3, the \emph{micro-zoom}, crops and upscales a tighter window around the Pass-2 prediction for the final click. Fovea offers two operating modes: the \emph{fast tier} runs Passes~1--2; the \emph{accuracy tier} runs all three passes. We begin with the cost model that motivates skipping Pass-1 decoding.

\subsection{Problem Setup and Cost Model}
\label{sec:cost}

A grounding instance consists of a screenshot $I$ of $W\times H$ pixels and a natural-language instruction $q$. The model predicts a click point, judged correct iff it falls inside the ground-truth bounding box. Under a pixel budget $B$ \citep{qwen25vl}, the image processor rescales $I$ to at most $B$ pixels and, after spatial patch merging, allocates one LLM visual token per 28$\times$28-pixel region on Qwen2.5-VL-based models (32$\times$32 on Qwen3-VL). The visual token count scales approximately linearly with $B$, whereas vision encoding and LLM prefill combine token-linear projections with quadratic self-attention (over full-attention ViT blocks and causal LLM layers), after which the coordinate string is generated token by token.

On high-resolution desktop interfaces, uniform downsampling is a major accuracy bottleneck \citep{screenspotpro}. Single-pass accuracy rises with pixel budget before plateauing: on Qwen2.5-VL-7B, the final 2.2$\times$ budget increase yields under +1\,pp (\cref{sec:efficiency}). Spatial pixel allocation is therefore a primary bottleneck for the frozen backbone, which reaches 53.1\% once pixels concentrate near the target rather than across the background.

We measure inference cost on three axes: visual tokens, total TFLOPs (spanning ViT encoding, LLM prefill, and KV-cached decoding), and exclusive-GPU wall-clock latency. Because small-batch autoregressive decoding re-reads model weights and KV caches at every step, it is memory-bandwidth-bound \citep{pope2022efficiently}; at batch size 1, model weight reads dominate memory traffic, so visual-token pruning alone yields little decoding speedup. A generative two-pass cascade that decodes coordinates on both passes cuts visual tokens by 57\% yet runs only 1.26$\times$ faster, whereas our decode-free fast tier at the same token scale runs 1.88$\times$ faster (\cref{sec:efficiency}). Token savings become proportional latency savings only when a pass eliminates decoding altogether.

\subsection{Decode-Free Multi-Quantity Readout}
\label{sec:readout}

\begin{figure}[t]
	\centering
	\includegraphics[width=0.65\linewidth]{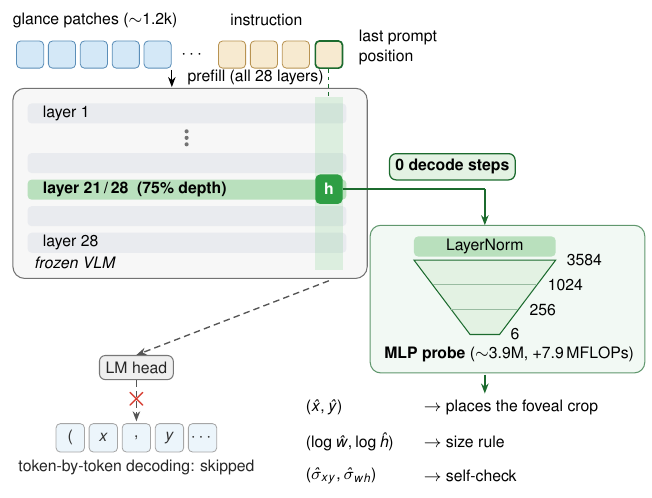}
	\caption{\textbf{How the probe reads a prefill hidden state.}
	The frozen VLM prefills the low-resolution glance. One hidden vector at the last prompt position and 75\% depth feeds a lightweight MLP that outputs coarse position, target size, and uncertainty. Autoregressive token-by-token decoding from the final layer is skipped entirely. Layer indices correspond to Qwen2.5-VL-7B.}
	\label{fig:probe}
\end{figure}

By the end of prefill, the frozen VLM already encodes a coarse target location, which our probe extracts from a single vector (\cref{fig:probe}). We run the backbone prefill-only on the glance input and extract the hidden state $\mathbf{h}$ at the \emph{last prompt position} from 75\% network depth: layer 21 of 28 for 7B-class backbones, layer 27 of 36 for 3B, and layer 48 of 64 for 32B. The probe $g_\theta$ applies LayerNorm followed by an MLP of dimensions $d\!\to\!1024\!\to\!256\!\to\!6$ with GELU activations, totaling 3.9M parameters for 7B backbones (under 0.1\% of backbone weights), 2.4M for 3B, and 5.5M for 32B (referred to collectively as the 5M probe).

To capture location, extent, and confidence jointly, $g_\theta$ maps $\mathbf{h}$ to six quantities trained under a multi-task heteroscedastic Laplace negative log-likelihood \citep{kendall2017uncertainties}:
\begin{equation}
\begin{aligned}
g_\theta(\mathbf{h}) &= \big(\hat{x},\hat{y},\;\log\hat{w},\log\hat{h},\;
\hat{\sigma}_{xy},\hat{\sigma}_{wh}\big),\\
\mathcal{L} &= \sum_{u\in\{x,y\}}\Big[\tfrac{|u-\hat{u}|}{\hat{\sigma}_{xy}}
+\log 2\hat{\sigma}_{xy}\Big]\\
&\quad+\sum_{v\in\{w,h\}}\Big[\tfrac{|\log v-\log\hat{v}|}{\hat{\sigma}_{wh}}
+\log 2\hat{\sigma}_{wh}\Big],
\end{aligned}
\label{eq:probe}
\end{equation}
where from the raw MLP output $\mathbf{z}\in\mathbb{R}^6$, $\hat{x}=\mathrm{sigmoid}(z_1)$ and $\hat{y}=\mathrm{sigmoid}(z_2)$ ($\hat{x},\hat{y}\in(0,1)$) denote normalized target center coordinates, $\log\hat{w}=z_3$ and $\log\hat{h}=z_4$ are unconstrained log-sizes yielding $\hat{w},\hat{h}\in(0,+\infty)$, and $\hat{\sigma}_{xy}=\mathrm{softplus}(z_5)+\epsilon$, $\hat{\sigma}_{wh}=\mathrm{softplus}(z_6)+\epsilon$ ($\epsilon=10^{-3}$) denote Laplace scale parameters supervised against ground-truth $(x, y, w, h)$ (with $w, h$ floored at $10^{-4}$ before taking $\log$).

Probe inference requires only 7.9\,MFLOPs and zero decode steps, extracting position, scale, and uncertainty in a single forward pass. Supporting our central thesis, the probe reads spatial structure already computed by the frozen VLM rather than fitting a complex nonlinear mapping of its own: replacing the MLP with a single linear projection (with or without LayerNorm) lowers ScreenSpot-Pro recall by only 0.8--1.7\,pp, showing that coarse target coordinates are close to linearly decodable (\cref{app:validity}).

Two simple rules make the readout portable across backbones. First, $\mathbf{h}$ is read at the token immediately preceding the first coordinate digit; Qwen-style guided prompts end there naturally, while fixed-format specialist models are teacher-forced up to that prefix (\cref{app:repro}). Second, reading at 75\% depth is optimal or tied across all three swept backbones (\cref{tab:layers}), consistent across random seeds, and transferred unchanged to the remaining two checkpoints. At this intermediate depth, multimodal spatial evidence has been aggregated before final-layer token formatting.

While only $(\hat{x},\hat{y})$ drives the deployed cascade, both auxiliary outputs serve clear roles. Jointly supervising size and uncertainty during training lifts offline ScreenSpot-Pro position recall by +1.2 to +3.4\,pp (\cref{sec:readout-quality}). At test time, $\hat{\sigma}_{xy}$ provides a failure self-check without additional VLM calls, and $(\hat{w},\hat{h})$ enables an optional low-resolution rule (\cref{app:routing}).

\subsection{Three-Pass Foveated Cascade}
\label{sec:cascade}

Fovea concentrates pixel budget progressively around the probe's initial estimate through three stateless passes over the unmodified frozen VLM. Executing Passes~1--2 forms the latency-oriented fast tier, while adding Pass~3 forms the accuracy tier; no tokens or KV caches are shared across passes:
\begin{itemize}[noitemsep, topsep=2pt]
	\item \textbf{Pass~1: glance.} Rescale $I$ to $B_1\approx 1.0$M px (roughly 1.2k visual tokens versus 7.3k for the 12.8M-px single pass) and run prefill only. The probe predicts $(\hat{x},\hat{y})$, size, and uncertainty at zero decode steps.
	\item \textbf{Pass~2: foveal crop.} Crop a window of size $cW\times cH$ ($c=0.6$) centered at $(\hat{x},\hat{y})$ and clamped within image bounds. Encode the crop independently at $B_2=3.2$M px, decode coordinates with the standard guided prompt, and project back to full-image coordinates to form the fast-tier prediction.
	\item \textbf{Pass~3: micro-zoom.} Crop a window of size $fW\times fH$ ($f=0.15$) around the Pass-2 click, upscale it 3$\times$ with Lanczos interpolation (capped by $B_2$), and decode refined coordinates. Rare parse failures fall back to Pass~2, yielding the accuracy-tier prediction.
\end{itemize}

We deploy both tiers without per-sample dynamic routing: the fast tier runs 1.88$\times$ faster than the single-pass baseline, and the accuracy tier runs 1.24$\times$ faster with substantial accuracy gains (\cref{app:routing} evaluates routing alternatives). Every pass executes as an independent VLM call sharing no visual tokens or KV cache, avoiding the cross-view interference that hurts multi-image fusion on frozen VLMs (\cref{sec:fusion}).

\subsection{Probe Training and Backbone Onboarding}
\label{sec:recipe}

The probe is lightweight and inexpensive to train. We sample 12{,}000 training instances across four public GUI datasets covering desktop, mobile, and web interfaces: 6{,}000 from OS-Atlas desktop (Windows and Linux) \citep{osatlas}, 2{,}000 from OS-Atlas mobile (\texttt{aw\_mobile}) \citep{osatlas}, 2{,}000 from GUIAct-Web \citep{guicourse}, and 2{,}000 from Mind2Web \citep{mind2web}. Splits are strictly disjoint at the parent-screenshot level so no image appears in both training and held-out sets. Caching glance features takes 1.5--3 GPU-hours once per backbone, after which MLP training finishes in minutes.

Readout depth and random seed are selected using held-out in-domain negative log-likelihood. Data mixing ratios are chosen via \emph{dev recall} (Pass-1 crop recall averaged over ScreenSpot-v2, OSWorld-G, and UI-Vision, without consulting click accuracy). ScreenSpot-Pro is excluded from probe training, checkpoint selection, and recipe selection (\cref{app:validity}); crop fractions predate the sensitivity sweeps of \cref{sec:knobs}. Onboarding a new frozen checkpoint is therefore mechanical: cache Pass-1 features once, fit the MLP in minutes, and apply the prefix rule if the model uses a fixed action template.

\section{Experiments and Analysis}
\label{sec:experiments}

\subsection{Setup and Parameter Settings}
\label{sec:setup}

\paragraph{Benchmarks.} We evaluate across three full benchmarks: ScreenSpot-Pro \citep{screenspotpro} (1{,}581 professional desktop instances), OSWorld-G \citep{jedi} (564 instances, evaluated on the original \texttt{OSWorld-G.json} instructions), and UI-Vision \citep{uivision} (5{,}479 desktop instances). OSWorld-G comprises 470 bounding-box, 40 polygon, and 54 refusal instances; neither arm refuses, so all 54 count as misses in our 564-case accuracy while records cover the 510 groundable cases.

\paragraph{Backbones.} We test five frozen checkpoints across scales and post-training regimes: general-purpose Qwen2.5-VL-3B, Qwen2.5-VL-7B \citep{qwen25vl}, and Qwen3-VL-32B \citep{qwen3vl}; UI-TARS-1.5-7B \citep{uitars,uitars15}, a native GUI agent post-trained with SFT and RL; and UI-Venus-Ground-7B \citep{uivenus}, an RFT grounding specialist. Qwen3-VL-32B follows its official 12.8M-px evaluation budget, and UI-Venus-Ground-7B follows its official 2.0M--4.8M-px bounding-box recipe (retaining the 2.0M-px minimum floor on cascade crops, yielding 6{,}702 vs.\ 5{,}298 mean visual tokens; \cref{app:repro}). Unless noted otherwise, efficiency and ablation experiments use Qwen2.5-VL-7B.

\paragraph{Parameter settings.} Fovea uses $B_1\approx 1.0$M px, $B_2=3.2$M px, $c=0.6$, $f=0.15$, and 3$\times$ Lanczos upscaling against a 12.8M-px single-pass baseline. Decoding is greedy throughout, retaining the shipped 1.05 repetition penalty on Qwen models. Each backbone uses its own 5M probe trained on the 12k four-source mixture. Predictions are projected back to native screenshot coordinates and scored by each benchmark's official spatial criterion (boundary-inclusive point-in-box, and exact point-in-polygon for OSWorld-G's 40 polygon targets) under identical prompts across arms, running on an eight-GPU NVIDIA A800 (80\,GB) node.

\paragraph{Exploratory subset.} Fusion diagnostics (\cref{sec:fusion}) and several negative explorations (\cref{app:negative}) use a fixed 250-instance seed-0 subset of ScreenSpot-Pro. Because subset accuracy differs from full-set accuracy by up to 5\,pp (23.6\% vs.\ 28.5\% for single-pass 7B), subset scores are compared only within-subset.

\subsection{Readout Quality Across Backbones}
\label{sec:readout-quality}

We first evaluate the Pass-1 probe before running downstream passes. Coarse crop recall measures the fraction of instances whose ground-truth box center falls inside the $c{=}0.6$ foveal window centered at $(\hat{x},\hat{y})$. On ScreenSpot-Pro, recall ranges from 72.5\% to 86.5\% across the five backbones, tracking each model's native grounding capability and peaking on Qwen3-VL-32B (comparable to 75--84\% on held-out validation splits). Across all five backbones, uncertainty $\hat{\sigma}_{xy}$ predicts glance misses at 0.71--0.82 AUC (0.80 on Qwen3-VL-32B), whereas size ranking is weaker (Spearman $\rho$ of 0.18--0.35, peaking at 0.35 on Qwen3-VL-32B) and unused in the deployed pipeline.

The 75\% readout depth transfers cleanly across backbones and random seeds, outperforming fragile shallower layers and monotonically degrading deeper layers (\cref{app:validity}). Compared with a position-only $\ell_1$ MLP in our initial 100k OS-Atlas ablation, jointly supervising size and uncertainty under \cref{eq:probe} lifts offline ScreenSpot-Pro crop recall across all three tested backbones: 72.1\%$\to$73.3\% (+1.2\,pp) on UI-TARS-1.5-7B, 76.5\%$\to$78.9\% (+2.4\,pp) on Qwen2.5-VL-7B, and 68.9\%$\to$72.3\% (+3.4\,pp) on Qwen2.5-VL-3B.

As expected at 1.0M-px glance resolution, clicking directly at $(\hat{x},\hat{y})$ lands inside tiny ground-truth boxes on only 1.4\% of ScreenSpot-Pro instances (22/1{,}581, or 1.7\% of the 1{,}292 enclosed targets). Instead, its 81.7\% coarse crop recall (+20.0\,pp above the best constant-point prior) places high-resolution crops where Pass~2 and Pass~3 lift click accuracy to 38.5\% and 53.1\%. Five validity controls in \cref{app:validity} provide evidence that the probe captures instruction-conditioned spatial information rather than relying solely on spatial priors.

\subsection{Main Results}
\label{sec:main-results}

Fovea's accuracy tier improves over the single-pass baseline on all three benchmarks (\cref{tab:main}): +24.6\,pp on ScreenSpot-Pro, +10.5\,pp on OSWorld-G, and +10.4\,pp on UI-Vision. On high-resolution ScreenSpot-Pro, it simultaneously cuts visual tokens by 37\% and runs 1.24$\times$ faster (\cref{sec:efficiency}). The fast tier prioritizes minimum latency, gaining +10.0\,pp on ScreenSpot-Pro and +2.9\,pp on UI-Vision at a 1.88$\times$ ScreenSpot-Pro speedup while matching single-pass accuracy on OSWorld-G (35.1\% vs.\ 35.6\%). All accuracy-tier gains are significant under paired McNemar tests ($p < 10^{-5}$), and retraining probes with alternate seeds shifts ScreenSpot-Pro by at most 0.8\,pp.

\begin{table}[!htbp]
	\centering
	\small
	\begin{tabular}{lccc}
		\toprule
		Configuration & SS-Pro & OS-G & UI-Vis \\
		\midrule
		Single pass      & 28.5 & 35.6 & 14.1 \\
		Fast tier        & 38.5 & 35.1 & 17.0 \\
		Accuracy tier    & \textbf{53.1} & \textbf{46.1} & \textbf{24.5} \\
		\quad$+$ Pass-2 upsc. & 52.9 & 45.9 & 24.4 \\
		\bottomrule
	\end{tabular}
	\caption{\textbf{Main accuracy results (\%) on three full benchmarks with Qwen2.5-VL-7B.} OS-G: OSWorld-G; UI-Vis: UI-Vision. \emph{+ Pass-2 upsc.} adds 1.5$\times$ upscaling to the Pass-2 crop before Pass~3. All entries are verified from per-sample records. Bold denotes the best result per column.}
	\label{tab:main}
\end{table}

To test whether magnifying earlier in the pipeline compounds gains, we ablate adding 1.5$\times$ upscaling to Pass~2 before Pass~3 (\emph{+ Pass-2 upsc.} in \cref{tab:main}). Early upscaling fails to improve accuracy (52.9\% vs.\ 53.1\% on ScreenSpot-Pro, with slight drops on all three benchmarks) while inflating visual tokens by 30\% (5{,}970 vs.\ 4{,}604; \cref{sec:efficiency}) and eroding speedup. Because Pass-2 magnification and Pass-3 micro-zooming target overlapping small-element errors, Fovea keeps Pass~2 at native 1.0$\times$ resolution and upscales only in Pass~3.

\begin{table}[!htbp]
	\centering
	\small
	\begin{tabular}{llcc}
		\toprule
		Method & Paradigm & SS-Pro & Speedup \\
		\midrule
		Single-pass baseline & Autoregressive & 28.5 & 1.00$\times$ \\
		DRS-GUI \citep{drsgui} & Region search & 40.9 & 0.47$\times^\dagger$ \\
		UI-Zoomer \citep{uizoomer} & Sampling-gated & 41.0 & -- \\
		ZoomClick \citep{zoomclick} & Multi-round zoom & 44.0 & -- \\
		GUI-Actor \citep{guiactor} & Attention head & 44.6 & -- \\
		\quad$+$ Verifier & Dual rerank & 47.7 & -- \\
		\midrule
		Fovea fast tier & Decode-free 2-pass & 38.5 & \textbf{1.88}$\times$ \\
		Fovea accuracy tier & Decode-free 3-pass & \textbf{53.1} & 1.24$\times$ \\
		\bottomrule
	\end{tabular}
	\caption{\textbf{Comparison with prior methods on ScreenSpot-Pro (Qwen2.5-VL-7B, 1,581 instances).} External accuracies (\%) are taken from published papers; cascades keep backbone weights frozen, whereas GUI-Actor's reported 44.6\%/47.7\% checkpoints unfreeze and fine-tune the full 7B backbone alongside its ${\sim}100$M action head (plus a fine-tuned 2B verifier). Speedups are computed relative to each method's corresponding single-pass baseline under its original experimental setting rather than direct cross-method measurements on identical hardware ($^\dagger$DRS-GUI from its supplementary Table~1 default $N{=}8$ setting, 12.8\,s / 27.1\,s); a dash (--) indicates unreported end-to-end latency. Bold denotes the best result per column.}
	\label{tab:context}
\end{table}

Against prior methods built on Qwen2.5-VL-7B (\cref{tab:context}), Fovea's accuracy tier reaches 53.1\%, outperforming the reported result of ZoomClick (44.0\%) by +9.1\,pp and GUI-Actor with its verifier (47.7\%) by +5.4\,pp. While DRS-GUI improves grounding accuracy at the cost of increased inference latency in its reported setting (0.47$\times$ relative to its own baseline) and other listed methods omit end-to-end latency, Fovea improves accuracy while reducing latency relative to its own single-pass baseline (1.24$\times$ in the accuracy tier and 1.88$\times$ in the fast tier). Because external methods rarely report latency or shared-harness results on OSWorld-G and UI-Vision, cross-paper comparisons focus on ScreenSpot-Pro.

Cross-backbone evaluation on ScreenSpot-Pro shows consistent gains across all five frozen checkpoints, each onboarded in 1.5--3 GPU-hours of feature caching and minutes of MLP training. Every checkpoint gains at least +9.4\,pp overall and improves across all six software domains: UI-TARS-1.5-7B gains +11.8\,pp, the RFT grounding specialist UI-Venus-Ground-7B gains +9.4\,pp (with 74.4\% of new hits on targets under 30\,px), and Qwen3-VL-32B gains +13.6\,pp to reach 70.5\% (\cref{tab:backbones}).

\begin{table}[!htbp]
	\centering
	\footnotesize
	\begin{tabular}{lcccccccc}
		\toprule
		Method & Dev & Creative & CAD & Scientific & Office & OS & Overall & $\Delta$ \\
		\midrule
		Qwen2.5-VL-7B      & 30.8 & 24.6 & 13.8 & 32.7 & 48.3 & 23.0 & 28.5 & \\
		\quad + Fovea      & 50.5 & 47.5 & 51.7 & 52.8 & 70.4 & 48.5 & 53.1 & \textbf{+24.6} \\
		\midrule
		Qwen2.5-VL-3B      & 20.7 & 24.9 & 15.7 & 30.3 & 41.3 & 15.3 & 24.7 & \\
		\quad + Fovea      & 33.4 & 31.4 & 28.7 & 37.0 & 58.7 & 34.7 & 36.6 & +11.9 \\
		\midrule
		UI-TARS-1.5-7B     & 34.4 & 39.3 & 32.2 & 47.6 & 64.8 & 33.7 & 41.6 & \\
		\quad + Fovea      & 49.8 & 48.4 & 50.2 & 57.9 & 72.6 & 43.9 & 53.4 & +11.8 \\
		\midrule
		UI-Venus-Ground-7B & 50.2 & 42.5 & 50.6 & 57.5 & 67.4 & 39.3 & 50.9 & \\
		\quad + Fovea      & 57.9 & 55.7 & 52.9 & 66.5 & 79.6 & 51.5 & 60.3 & +9.4 \\
		\midrule
		Qwen3-VL-32B       & 48.2 & 57.2 & 52.9 & 63.4 & 77.0 & 43.4 & 56.9 & \\
		\quad + Fovea      & 69.6 & 66.3 & 65.5 & 68.9 & 87.0 & 68.9 & \textbf{70.5} & +13.6 \\
		\bottomrule
	\end{tabular}
	\caption{\textbf{Cross-backbone generalization (\%) on ScreenSpot-Pro across all 1,581 instances.} Domain counts: Dev 299, Creative 341, CAD 261, Scientific 254, Office 230, and OS 196; $\Delta$ is displayed subtraction. Each frozen backbone uses a 5M probe trained on the same 12k recipe. Bold marks the highest overall accuracy and largest gain.}
	\label{tab:backbones}
\end{table}

\subsection{Efficiency: The Full Cost Ledger}
\label{sec:efficiency}

Grounding cost spans visual tokens, total TFLOPs (ViT encoding, LLM prefill, and KV-cached decoding), and exclusive-GPU wall-clock latency. Arithmetic FLOPs and wall-clock latency diverge sharply because small-batch coordinate decoding is memory-bandwidth-bound \citep{pope2022efficiently}.

\paragraph{Deconstructing the computational ledger.}
In \cref{tab:efficiency}, a controlled generative two-pass baseline matches Fovea's fast tier in accuracy (38.3\% vs.\ 38.5\%) and uses slightly fewer TFLOPs (84.1 vs.\ 86.6\,TF), yet takes 2.940\,s versus 1.971\,s for the fast tier (a 0.97\,s delay for zero gain):
\begin{itemize}[noitemsep, topsep=1pt, parsep=0pt, partopsep=0pt]
	\item \textbf{Prefill and ViT:} On ScreenSpot-Pro, generative Pass~1 happens to yield slightly smaller average crops (3{,}097 vs.\ 3{,}221 visual tokens), saving 1.9\,TF of prefill and 0.8\,TF of ViT compute while Fovea saves 0.2\,TF of decoding.
	\item \textbf{Memory-bound decoding:} Decoding represents under 0.5\% of total arithmetic (0.22--0.42\,TF), yet each generative call executes 13.8 sequential decode steps on average, re-reading model weights and KV caches at batch size 1. Replacing generative Pass~1 with a single MLP forward pass (7.9\,MFLOPs, <1\,ms) converts the 56\% visual-token cut into a 1.88$\times$ speedup.
\end{itemize}

\begin{table}[!htbp]
	\centering
	\footnotesize
	\setlength{\tabcolsep}{4.5pt}
	\begin{tabular}{lccccccc}
		\toprule
		Configuration & Acc. & Vis.\ Tok. & ViT TF & Prefill TF & Decode TF & Total TF & Latency (s) \\
		\midrule
		Single pass             & 28.5 & 7{,}262 & 58.4 & 121.6 & 0.25 & 180.2 & 3.698 (1.00$\times$) \\
		Generative two-pass$^*$ & 38.3 & \textbf{3,097} & \textbf{18.0} & \textbf{65.7}  & 0.42 & \textbf{84.1}  & 2.940 (1.26$\times$) \\
		Fast tier               & 38.5 & 3{,}221 & 18.8 & 67.6  & \textbf{0.22} & 86.6  & \textbf{1.971} (\textbf{1.88}$\times$) \\
		Accuracy tier           & \textbf{53.1} & 4{,}604 & 26.8 & 98.1 & 0.42 & 125.3 & 2.987 (1.24$\times$) \\
		\quad$+$ Pass-2 upsc.   & 52.9 & 5{,}970 & 36.1 & 117.8 & 0.42 & 154.4 & 3.604 (1.03$\times$) \\
		\bottomrule
	\end{tabular}
	\caption{\textbf{Full efficiency and cost ledger on ScreenSpot-Pro (Qwen2.5-VL-7B, per-sample means).} Speedup is paired against the 12.8M-px single-pass baseline on an interleaved 160-instance subset (+8 warmup), replicated across two exclusive A800 GPUs. Analytical TFLOPs (1 MAC = 2 FLOPs) sum ViT, LLM prefill, and KV-cached decoding ($\pm 0.1$\,TF cross-check). $^*$Generative two-pass decodes coordinates in Pass~1 using mean observed step counts for TFLOPs. Bold denotes the best result per column.}
	\label{tab:efficiency}
\end{table}

\begin{figure}[!htbp]
	\centering
	\includegraphics[width=0.62\linewidth]{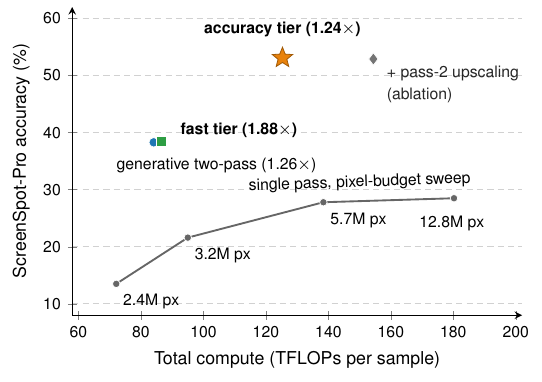}
	\caption{\textbf{Accuracy versus total compute Pareto frontier on ScreenSpot-Pro (Qwen2.5-VL-7B, full set).}
	Single-pass scaling saturates rapidly at high pixel budgets. Fovea's fast and accuracy tiers shift the accuracy-compute curve upward; although generative two-pass matches the fast tier's arithmetic TFLOPs, its extra Pass-1 decode steps add nearly one second of memory-bound latency.}
	\label{fig:pareto}
\end{figure}

The accuracy tier exploits this saved latency budget. Skipping Pass-1 decoding saves roughly 1.0\,s while matching two-pass generative accuracy (38.5\% vs.\ 38.3\%). Spending that saved second on Pass~3's 3$\times$ micro-zoom lifts accuracy by +14.6\,pp to 53.1\%, while still using 37\% fewer visual tokens (4{,}604 vs.\ 7{,}262), 30\% fewer TFLOPs (125.3 vs.\ 180.2\,TF), and running 1.24$\times$ faster than single-pass inference (2.987\,s vs.\ 3.698\,s; \cref{fig:pareto}). Adding the measured 0.97\,s Pass-1 decoding overhead projects a three-pass generative variant to roughly 3.96\,s, which would erase this wall-clock advantage over single-pass inference. All timings include CPU cropping, Lanczos resizing, preprocessing, probe execution, and GPU synchronization (\cref{app:repro}).

\subsection{Why Independent Calls: Fusion Decomposition}
\label{sec:fusion}

A natural alternative to stateless passes is concatenating the downsampled global view and the high-resolution crop inside a single multi-image prompt. On frozen backbones, however, multi-view context fusion degrades accuracy sharply: on the 250-sample ScreenSpot-Pro exploratory subset, unified context drops Qwen2.5-VL-3B from 26.8\% (crop-only) to 15.2\%, and collapses Qwen2.5-VL-7B to 6.4\%. Controlled interventions on the 3B subset decompose this 11.6\,pp drop into three components:
\begin{itemize}[noitemsep, topsep=1pt, parsep=0pt, partopsep=0pt]
	\item \textbf{Visual encoding pollution (+4.0\,pp):} joint self-attention between low-resolution global tokens and high-resolution crop tokens dilutes local detail; masking crop-to-global attention recovers +4.0\,pp.
	\item \textbf{Coordinate frame misalignment (+2.4\,pp):} competing spatial reference frames between full-screen and crop patches distort positional addressing; re-anchoring crop coordinates restores +2.4\,pp.
	\item \textbf{Residual multi-view gap (5.2\,pp):} a 5.2\,pp deficit remains after both interventions, reflecting frozen VLMs' sensitivity to multi-image grounding prompts without task-specific fine-tuning.
\end{itemize}
This breakdown aligns with ZoomClick's observation that cross-round visual context hurts frozen cascades \citep{zoomclick}. By issuing stateless single-image calls and mapping coordinates back arithmetically after each pass, Fovea avoids both cross-scale attention dilution and positional ambiguity without fine-tuning.

\subsection{Why the Third Pass Works: Upscaling, Not Reframing}
\label{sec:pass3}

Failure analysis before Pass~3 (\cref{sec:taxonomy}) shows that 43.4\% of all ScreenSpot-Pro instances fail from in-crop near-misses rather than glance misses, motivating an $f{=}0.15$ micro-zoom upscaled 3$\times$ around the Pass-2 click. To separate spatial reframing from pixel magnification, we ablate re-querying the identical $f{=}0.15$ window at native 1$\times$ resolution without upscaling. Native 1$\times$ reframing drops accuracy to 35.4\%, trailing even the two-pass fast tier (38.5\%) by 48 net hits, whereas 3$\times$ upscaling lifts accuracy to 53.1\%. Because all three arms share identical Pass-1 and Pass-2 states, the gap isolates Pass~3: without magnification, tight cropping strips surrounding context and displaces 153 otherwise correct predictions, predominantly targets with short sides below 25\,px.

Cascade depth also interacts with display resolution. On 1080p benchmarks (OSWorld-G and UI-Vision), Pass~2 alone yields modest shifts ($-$0.5 to +2.9\,pp), whereas Pass~3's 3$\times$ magnification unlocks gains above +10\,pp. Conversely, when a large backbone already achieves a strong single-pass baseline at a benchmark's native display resolution, extra passes yield diminishing or slightly negative returns (\cref{sec:discussion}).

\subsection{One Coverage-Density Trade-Off for Both Crop Knobs}
\label{sec:knobs}

Three-point sweeps over both cropping hyperparameters (\cref{tab:knobs}) follow a shared \emph{coverage-density trade-off}: tighter windows lower target containment but raise effective pixel density once enclosed. For the Pass-3 fraction $f$, $f{=}0.10$ captures only 36.2\% of Pass-2 misses despite achieving the highest conditional hit rate (62.5\%), whereas $f{=}0.20$ raises containment to 49.2\% but dilutes conditional conversion to 56.0\% while tripling marginal token cost (162 vs.\ 52 tokens per +1\,pp). Here $f{=}0.15$ peaks at 53.1\%.

The Pass-2 fraction $c$ behaves analogously: $c{=}0.4$ truncates recall (68.1\% containment), whereas $c{=}0.7$ lifts containment to 85.3\% but triggers the $B_2$ resolution cap on 18.2\% of crops, causing downsampling. In the accuracy-token plane, $c{=}0.6$ outperforms $c{=}0.7$; the $f{=}0.10$ economy tier is detailed in \cref{app:pass3-variants}.

\begin{table}[!htbp]
	\centering
	\small
	\begin{tabular}{lccc}
		\toprule
		Window & Acc. & Inside & Hit inside \\
		\midrule
		$f=0.10$        & 50.5 & 36.2 & \textbf{62.5} \\
		$f=0.15^\star$  & \textbf{53.1} & 45.0 & 61.2 \\
		$f=0.20$        & 52.6 & \textbf{49.2} & 56.0 \\
		\midrule
		$c=0.4$         & 49.7 & 68.1 & \textbf{70.9} \\
		$c=0.6^\star$   & \textbf{53.1} & 81.7 & 64.6 \\
		$c=0.7$         & 52.2 & \textbf{85.3} & 60.9 \\
		\bottomrule
	\end{tabular}
	\caption{\textbf{Three-point sweeps (\%) of both cropping knobs on ScreenSpot-Pro (accuracy tier).} Deployed settings are marked $\star$. \emph{Inside} measures target containment (over the 973 Pass-2 misses for $f$; over all 1{,}581 instances for $c$); \emph{Hit inside} measures conditional accuracy when enclosed. Bold marks the highest value within each three-point sweep.}
	\label{tab:knobs}
\end{table}

\paragraph{Glance budget.}\label{sec:budget}
Sweeping $B_1$ with probes retrained per budget places 1.0M px at the cost-accuracy knee (the 0.5M and 2.0M sweep probes train on single-source OS-Atlas 12k data, compared against the deployed four-source 12k 1.0M probe end-to-end and the matching single-source 12k 1.0M probe for recall). Halving $B_1$ to 0.5M px drops ScreenSpot-Pro crop recall by 8.3\,pp (72.8\% vs.\ 81.1\%) and end-to-end accuracy by 6.0\,pp (47.1\% vs.\ 53.1\%). Doubling $B_1$ to 2.0M px adds +2.3\,pp recall (83.4\%) and +1.3\,pp accuracy (54.4\%) at twice the glance tokens, eroding roughly one-third of the fast tier's token savings.

\subsection{Failure Taxonomy: Before and After the Third Pass}
\label{sec:taxonomy}

\begin{figure}[t]
	\centering
	\includegraphics[width=0.96\linewidth]{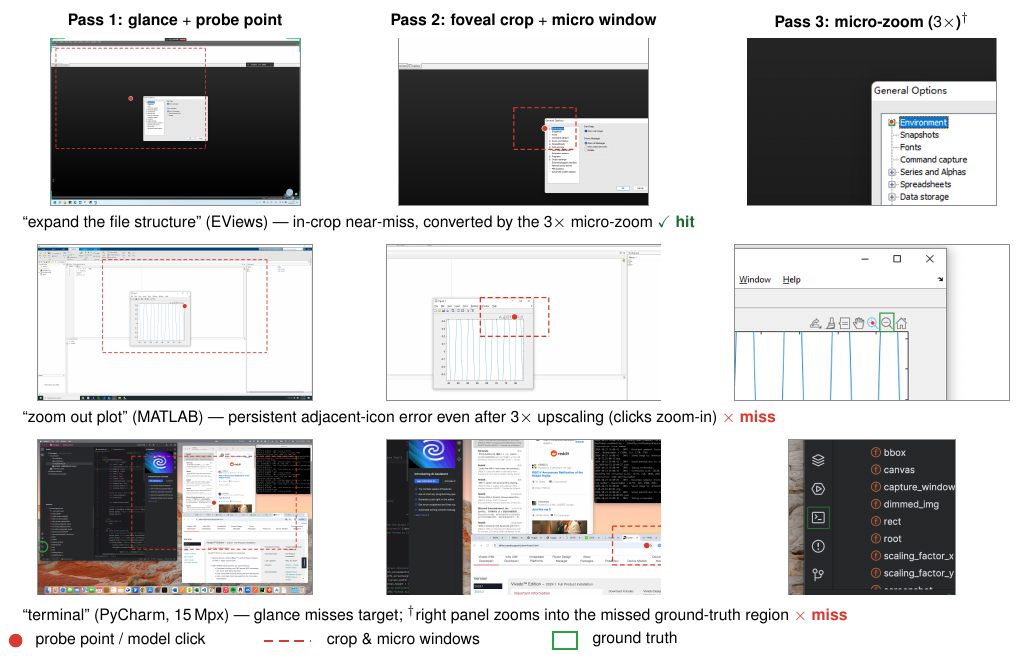}
	\caption{\textbf{Pass-by-pass behavior of Fovea on three ScreenSpot-Pro instances (Qwen2.5-VL-7B).}
	Columns display the Pass-1 glance with the probe's predicted point, the Pass-2 foveal crop with the micro-zoom window, and the 3$\times$ Pass-3 micro-zoom ($^\dagger$for the bottom glance-loss case, the right panel zooms into the missed ground-truth region rather than a Pass-3 crop).
	Top: an in-crop near-miss corrected by Pass~3 (hit). Middle: persistent adjacent-icon error where the model clicks the neighboring zoom-in icon even after 3$\times$ upscaling (miss). Bottom: on a 15\,Mpx canvas, the Pass-1 crop misses the target entirely (miss).}
	\label{fig:qualitative}
\end{figure}

Before Pass~3, the primary bottleneck on Qwen2.5-VL-7B is in-crop recognition rather than glance localization: in-crop misses (where Pass~2 receives the target in frame but clicks outside its box) make up 43.4\% of instances and cluster on small icons. Because an $f{=}0.15$ window around the wrong Pass-2 click still encloses the true target on 63.4\% of these near-misses, Pass~3 directly repairs them. In-crop misses likewise dominate on the other swept backbones (45.2\% on 3B and 31.8\% on UI-TARS-1.5-7B), and Pass-3 gains track this rate. After Pass~3, 742 total errors remain (285 glance losses and 457 in-crop misses), cutting the in-crop error rate to 28.9\%. Two residual bottlenecks stand out: an icon-semantics gap (26.2\% final accuracy on icons vs.\ 69.7\% on text even at 3$\times$ zoom) and ultra-high-resolution displays (28.8\% glance miss rate at 8--100\,Mpx vs.\ 9.7\% at 2--4\,Mpx). \Cref{fig:qualitative} shows one recovered near-miss and both failure modes.

\paragraph{Conditional in-crop accuracy and error decomposition.}
Conditioning on the \emph{probe-hit subset} (targets enclosed by the Pass-1 crop) separates glance misses from in-crop recognition. Over all 1{,}581 instances, the 7B probe encloses 81.7\% (1{,}292) and misses 18.3\% (289). Within the enclosed subset, Pass~2 reaches 46.9\% and Pass~3 reaches 64.6\%. Across all 1{,}581 instances, Pass~3 converts 269 misses into hits against 38 regressions (7.1:1 ratio).

Because the probe-hit subset is self-selected and excludes ultra-dense screens where glance misses concentrate, its 64.6\% accuracy is not an oracle upper bound, and the 11.5\,pp gap above deployed accuracy (53.1\%) likely overstates the gain achievable from improving glance recall alone. Even when Pass~1 succeeds, 35.4\% of enclosed targets still fail, confirming that fine-grained in-crop recognition dominates remaining errors. Across all five backbones (\cref{app:oracle}), conditional Pass-3 accuracy spans 49.7\% on 3B to 81.3\% on 32B.

\section{Discussion and Limitations}
\label{sec:discussion}

\paragraph{Role of the auxiliary readouts.}
In deployment, $\hat{\sigma}_{xy}$ serves as a self-check rather than a router: it ranks Pass-1 misses across backbones at zero extra calls, whereas confidence-threshold routing trails always running the cascade (50.6\% vs.\ 52.6\% across four benchmarks; \cref{app:routing}). On the three main benchmarks the cascade always wins, so Fovea routes nothing. Predicted target size $(\hat{w},\hat{h})$ helps at the low-resolution boundary: on ScreenSpot-v2 \citep{osatlas}, where single-pass inference reaches 89.2\% versus 86.6\% for the forced cascade, one predicted-size threshold restores single-pass accuracy without additional VLM calls (\cref{app:routing}).

\paragraph{Operating boundary on strong native-resolution baselines.}
A second boundary emerges when a strong backbone already achieves a relatively strong single-pass baseline at native display resolution (\cref{tab:q3vl}). On OSWorld-G, single-pass Qwen3-VL-32B reaches 63.7\%, and forcing the cascade lowers accuracy to 62.1\% (accuracy tier) and 58.9\% (fast tier), despite yielding +13.6\,pp on ScreenSpot-Pro and +7.7\,pp on UI-Vision. Conditioning on crop-hit instances shows that Pass~3 still improves over single-pass within enclosed targets (76.4\% vs.\ 74.8\%) and on the smallest elements; what shifts the net balance is the penalty of occasional glance misses on targets the 32B single pass already resolves. Fovea thus delivers its largest gains where display resolution starves the backbone's recognition capacity.

\begin{table}[t]
	\centering
	\small
	\begin{tabular}{lccc}
		\toprule
		Configuration & SS-Pro & OS-G & UI-Vis \\
		\midrule
		Single pass   & 56.9 & \textbf{63.7} & 31.4 \\
		Fast tier     & 65.2 & 58.9 & 32.0 \\
		Accuracy tier & \textbf{70.5} & 62.1 & \textbf{39.1} \\
		\bottomrule
	\end{tabular}
	\caption{\textbf{Qwen3-VL-32B accuracy (\%) across three full benchmarks.} Fovea improves substantially on ScreenSpot-Pro and UI-Vision, whereas single-pass inference prevails on OSWorld-G where the 32B backbone already has a strong single-pass baseline at 1080p resolution. Bold denotes the best result per column.}
	\label{tab:q3vl}
\end{table}

\paragraph{Internal hidden-state readout vs.\ tool-calling pipelines.}
External zoom and multi-agent pipelines that invoke crop actions through text generation \citep{deepeyes,foveatedreasoning,megagui} trade white-box simplicity for two sources of runtime overhead. First, emitting text coordinates or tool calls on intermediate steps incurs memory-bound autoregressive decoding before the next crop can run; in our controlled same-backbone comparison (\cref{tab:efficiency}), adding a single generative Pass~1 adds 0.97\,s at equal accuracy compared with Fovea's <1\,ms hidden-state probe (\cref{app:tool_agents}). Second, stateful multi-turn loops that retain historical views inside one VLM context inflate attention compute and induce cross-view interference (\cref{sec:fusion}), whereas Fovea executes stateless single-image passes (at the cost of requiring white-box hidden-state access rather than black-box APIs).

\paragraph{Limitations.}
First, our probe requires 1.5--3 GPU-hours of feature caching over 12k labeled GUI instances per backbone, and all five evaluated checkpoints belong to the Qwen-VL architecture family; verifying transfer across non-Qwen VLM families remains necessary. Second, while ScreenSpot-Pro is excluded from probe training and selection (aside from the 250-instance subset used for exploratory diagnostics), the 12k data-mixing ratio was chosen via Pass-1 dev recall averaged over ScreenSpot-v2, OSWorld-G, and UI-Vision (never their click accuracies), so OSWorld-G and UI-Vision are not strictly isolated from recipe selection. Third, running multiple passes is counterproductive on low-resolution displays (ScreenSpot-v2) or regimes with a strong native-resolution single-pass baseline (Qwen3-VL-32B on OSWorld-G), and our wall-clock speedups are anchored on high-resolution ScreenSpot-Pro where single-pass prefill is expensive; on 1080p benchmarks (OSWorld-G and UI-Vision), the three-pass accuracy tier trims visual tokens by only 1.3--9.7\% and thus trades modest extra decode latency for +10.4--10.5\,pp accuracy gains. Fourth, external comparisons in \cref{tab:context} rely on published ScreenSpot-Pro accuracies because prior cascades omit shared-harness latency ledgers, while icon semantics and ultra-large screens remain open (\cref{sec:taxonomy}).

\paragraph{Future work.}
Natural next steps include embedding Fovea inside long-horizon desktop and web agent loops to measure trajectory speedups, testing zero-shot probe transfer across fine-tuned sibling checkpoints, evaluating spatial invariance under controlled UI layout perturbations, and extending decode-free prefill readout to dense VQA.

\section{Related Work}
\label{sec:related}

\paragraph{Visual GUI grounding.}
Autonomous GUI agents interact with software either through structured DOM and accessibility trees \citep{mind2web} or directly from pixel screenshots \citep{seeclick,cogagent}, which remain available across native desktop software, Canvas/WebGL views, and remote streams. Despite rapid progress in general-purpose VLMs \citep{qwen25vl,qwen3vl} and GUI-post-trained models \citep{osatlas,uground,showui,aguvis,uitars,uivenus}, mapping instructions to tiny widgets on ultra-high-resolution displays (e.g., ScreenSpot-Pro; \citealp{screenspotpro}) remains bottlenecked by pixel-budget downsampling and coordinate serialization, motivating explicit positional markers \citep{v2p} and inference-time zooming.

\paragraph{Coarse-to-fine cascades and visual token pruning.}
Visual token pruning accelerates prefill \citep{fastv,sparsevlm,visionzip} yet leaves decode latency and initial downsampling loss intact. Active zooming on natural images \citep{vstar,mllmslook,zoomeye,deepeyes,foveatedreasoning} inspired GUI cascades using iterative narrowing \citep{iterativenarrowing}, multi-stage search \citep{dimogui,megagui,regionfocus,zoomclick}, uncertainty gating \citep{autofocus,uizoomer}, region search \citep{drsgui}, and RL zooming \citep{guic2}. Many prior cascades rely on autoregressive coordinate generation to guide cropping or invoke external search modules (e.g., MCTS in DRS-GUI, running 2.1$\times$ slower than its own single-pass baseline in its reported setting), and rarely report complete wall-clock or TFLOP ledgers; Fovea skips Pass-1 decoding via a single hidden-state readout to improve accuracy, latency, and compute jointly.

\paragraph{Grounding without coordinate decoding.}
GUI-Actor \citep{guiactor} avoids coordinate-string generation by training a ${\sim}100$M-parameter attention action head over visual tokens (and full-parameter fine-tuning the 7B VLM backbone plus a 2B verifier for its headline 44.6\%/47.7\% results), while BAMI \citep{bami} mitigates grounding biases without retraining. Fovea instead repurposes a lightweight probing classifier \citep{alain2016probes,belinkov2022probing} as a Pass-1 system primitive: a 2.4--5.5M MLP reads coarse position, scale, and uncertainty from a single last-prompt hidden vector of a frozen checkpoint in minutes of training, funding high-resolution foveated crops that reach 53.1\% on ScreenSpot-Pro versus 44.6\% for GUI-Actor-7B (47.7\% with its verifier).

\paragraph{Prefill-stage target awareness.}
Concurrent work independently confirms that target localization emerges before decoding. InnerZoom \citep{innerzoom} observes that intermediate decoder layers attend to target regions before losing precision at output layers, applying SFT and RL so single-pass generation retains that signal. Re-Prefill \citep{reprefill} shows that prefill selects candidate elements while decoding refines coordinates, using training-free cross-layer attention to run a second guided prefill. Rather than retraining the VLM or paying a second full-image prefill, Fovea reads the first prefill state directly via a tiny probe, skips Pass-1 decoding, and invests the saved latency in high-resolution crops.

\section{Conclusion}
\label{sec:conclusion}

Autoregressive token generation is an inefficient medium for coarse spatial localization: by 75\% prefill depth, a frozen VLM already represents where to look in a nearly linearly decodable hidden state, while small-batch coordinate decoding pays memory-bandwidth latency without adding coarse spatial information. Decoupling coarse region readout from fine-grained coordinate refinement alters the accuracy-latency trade-off of visual grounding. By pairing a zero-decode Pass-1 MLP probe (regularized by auxiliary scale and uncertainty supervision) with stateless foveated cropping and 3$\times$ micro-zooming, Fovea improves accuracy while simultaneously cutting visual tokens, total TFLOPs, and wall-clock latency on high-resolution professional screens. Our controlled interventions clarify why stateless calls, pixel magnification rather than spatial reframing, and resolution-aware operating boundaries govern frozen VLM cascades. More broadly, lightweight intermediate-layer readouts offer a practical systems primitive, rather than solely an interpretability lens, for latency-sensitive multimodal agents.

\bibliographystyle{plainnat}
\bibliography{references}

\clearpage
\appendix
\crefalias{section}{appendix}

\section{Probe Validity Controls}
\label{app:validity}

Could the probe be fitting spatial dataset priors rather than reading representations computed by the frozen VLM? Five controls on Qwen2.5-VL-7B (\cref{tab:validity}) provide evidence that it reads instruction-conditioned spatial structure.

\paragraph{The readout tracks the instruction.}
On held-out screenshots paired with multiple instructions (67 screens, 2{,}400 instances, and 63{,}445 same-screen pairs), readout shifts between two instructions on the same image track ground-truth target shifts (magnitude Spearman $\rho = 0.612$, median direction cosine $0.958$; $p$-values are omitted because pairs share screens). Permuting readouts across instructions on the same screenshot collapses crop recall by 37.3\,pp, from 80.3\% to 43.0\%. On ScreenSpot-Pro itself the same-screen test is underpowered (only 47 tightly clustered pairs), so the held-out split provides the primary test.

\paragraph{It clears the strongest position prior by 20 points.}
The optimal constant-point predictor fit on training labels achieves 61.7\% crop recall on ScreenSpot-Pro, and predicting the image center achieves 40.8\%, compared with 81.7\% for the deployed probe. Training and ScreenSpot-Pro spatial distributions also diverge substantially (symmetric KL divergence of 2.5), indicating that spatial priors alone are insufficient to explain this recall.

\paragraph{Shuffled labels collapse to the prior band.}
Fitting the same 5M MLP on label-shuffled cached features drives ScreenSpot-Pro recall down to 39.6--47.5\% across three seeds while training loss still decreases, confirming that while the MLP has capacity to memorize 12k pairs, memorization does not generalize.

\paragraph{A linear probe nearly suffices.}
Replacing the MLP with a single linear layer achieves 79.8\% ScreenSpot-Pro recall (80.7\% with LayerNorm) versus 81.5\% for the offline MLP, while preserving uncertainty discrimination ($\hat{\sigma}_{xy}$ AUC of 0.780 and 0.804 vs.\ 0.779). Coarse coordinates are therefore nearly linearly decodable from $\mathbf{h}$.

\paragraph{The readout position matters.}
Training the identical MLP on mean-pooled visual-token states from the same layer reaches only 54.3--56.0\% recall, below the constant-point prior: instruction-conditioned target location is aggregated at the final prompt token rather than distributed across visual tokens.

\begin{table}[!htbp]
	\centering
	\small
	\begin{tabular}{lc}
		\toprule
		Predictor & Recall \\
		\midrule
		Deployed ${\sim}5$M MLP probe          & \textbf{81.5} \\
		LayerNorm $+$ linear probe             & 80.7 \\
		Purely linear probe                    & 79.8 \\
		Best constant point (fit on training labels) & 61.7 \\
		Same MLP on mean-pooled visual features & 54.3--56.0 \\
		Same MLP trained on shuffled labels     & 39.6--47.5 \\
		Image center                            & 40.8 \\
		\bottomrule
	\end{tabular}
	\caption{\textbf{Probe validity controls on ScreenSpot-Pro (Qwen2.5-VL-7B, crop recall in \% at $c{=}0.6$).} Probe rows are evaluated offline on cached features; the constant-point comparison in the text references the 81.7\% end-to-end record. Ranges span three random seeds, and bold marks the highest offline recall.}
	\label{tab:validity}
\end{table}

The layer-depth profile reinforces these controls (\cref{tab:layers}). Reading at 75\% depth is optimal or tied across all three swept backbones, whereas recall declines monotonically toward the final layer as representations reformat for token emission. At 50\% depth, 7B-class probes become seed-unstable under a higher $10^{-3}$ learning rate ($77\pm34\%$), and the 3B model lags sharply even at the deployed $3\times10^{-4}$ rate, indicating that spatial grounding consolidates deeper in smaller models.

\begin{table}[!htbp]
	\centering
	\small
	\begin{tabular}{lccc}
		\toprule
		Depth & 3B & 7B & UI-TARS \\
		\midrule
		50\% & 73.1$\pm$0.5 & 91.6$\pm$0.3 & 93.9$\pm$0.2 \\
		75\% & \textbf{89.1$\pm$0.2} & \textbf{91.8$\pm$0.2} & \textbf{94.4$\pm$0.0} \\
		90\% & 84.8$\pm$0.4 & 89.6$\pm$0.2 & 91.8$\pm$0.2 \\
		Last & 82.8$\pm$0.2 & 87.6$\pm$0.2 & 90.9$\pm$0.2 \\
		\bottomrule
	\end{tabular}
	\caption{\textbf{Readout layer sweep showing held-out crop recall (\%, mean$\pm$std over 5 seeds) by relative depth.} Swept on Qwen2.5-VL-3B (36 layers), Qwen2.5-VL-7B (28 layers), and UI-TARS-1.5-7B (28 layers) using an initial single-source probe; depth rankings transfer across data mixtures. Bold denotes the best result per column.}
	\label{tab:layers}
\end{table}

\paragraph{Data recipe and cross-domain generalization.}
\Cref{tab:recipe} compares our four-source 12k mixture against single-source training on Qwen2.5-VL-7B (3-seed means). Mobile-only training degrades cross-domain dev recall to 73.4\%, while scaling single-source desktop data from 25k to 100k exhibits scale-transfer divergence: in-domain held-out recall climbs from 82\% to 88\%, yet cross-domain dev recall drops from 81.8\% to 80.4\% (and ScreenSpot-Pro recall drops from 81.8\% to 79.0\%). Mixing 12k image-disjoint examples across desktop, mobile, and web sources achieves the highest dev recall (83.2\%) with 8$\times$ less data than the 100k desktop run; the held-out-NLL-selected seed reaches 81.5\% offline recall on ScreenSpot-Pro (81.7\% end-to-end).

\begin{table}[!htbp]
	\centering
	\small
	\begin{tabular}{lcc}
		\toprule
		Training recipe & Dev recall & SS-Pro recall \\
		\midrule
		Pure mobile 12k (\texttt{aw\_mobile})     & 73.4 & -- \\
		Single-source desktop 12k (OS-Atlas)      & 81.3 & -- \\
		Single-source desktop 25k (OS-Atlas)      & 81.8 & \textbf{81.8} \\
		Single-source desktop 50k (OS-Atlas)      & 81.1 & -- \\
		Single-source desktop 100k (OS-Atlas)     & 80.4 & 79.0 \\
		Four-source 12k (6/2/2/2k, deployed)      & \textbf{83.2} & 81.0 \\
		Four-source 25k                           & 83.0 & -- \\
		\bottomrule
	\end{tabular}
	\caption{\textbf{Probe data-recipe ablation on Qwen2.5-VL-7B (3-seed mean crop recall in \% at $c{=}0.6$).} Dev recall averages Pass-1 recall across ScreenSpot-v2, OSWorld-G, and UI-Vision (\cref{sec:recipe}); dashes (--) denote intermediate sweeps not evaluated on ScreenSpot-Pro. Bold denotes the best result per column.}
	\label{tab:recipe}
\end{table}

\section{Adaptive Computation, Soft Routing, and Low-Resolution Screens}
\label{app:routing}

On the three primary high-resolution benchmarks with Qwen2.5-VL-7B, Fovea's accuracy tier improves uniformly over single-pass inference, leaving little headroom for dynamic routing. To quantify routing policies across display regimes, we evaluate offline routers over paired records spanning the three main benchmarks plus ScreenSpot-v2 (using earlier-generation cascade records as a low-resolution stressor). Macro-averaged across all four benchmarks, dataset-level resolution routing reaches 53.2\%, a single per-sample predicted-size threshold (routing to single-pass when predicted size exceeds ${\sim}84$\,px at 12.8M-px scale) reaches 52.7\%, always running the cascade reaches 52.6\%, and always running single-pass reaches 41.9\%. Although an oracle router reaches 58.3\%, gating on $\hat{\sigma}_{xy}$ peaks at only 50.6\%, confirming its self-check role.

Predicted size helps specifically at the low-resolution boundary. On ScreenSpot-v2, targets are large enough that single-pass inference outperforms the forced cascade (89.2\% vs.\ 86.6\%). The single-line size cut above restores single-pass inference on large targets without additional VLM calls, requiring only coarse binary separation of very large widgets rather than high global rank correlation (\cref{sec:readout-quality}). We leave this rule undeployed.

\section{Multi-Backbone Conditional In-Crop Accuracy}
\label{app:oracle}

\Cref{tab:oracle_all} decomposes Pass-1 crop containment and conditional in-crop accuracy across all five backbones on ScreenSpot-Pro. Conditional Pass-3 accuracy scales with backbone strength from 49.7\% on Qwen2.5-VL-3B to 81.3\% on Qwen3-VL-32B; because each subset is selected by its own probe, these figures are not oracle crop ceilings. Every checkpoint achieves positive net Pass-3 recovery, with recovery-to-harm ratios ranging from 2.1:1 up to 7.1:1 on Qwen2.5-VL-7B.

\begin{table}[!htbp]
	\centering
	\footnotesize
	\setlength{\tabcolsep}{4.5pt}
	\begin{tabular}{lcccccc}
		\toprule
		Backbone & Glance recall & Pass~2 acc. & Pass~3 acc. & Cond.\ Pass~2 & Cond.\ Pass~3 & Recovered / degraded \\
		\midrule
		Qwen2.5-VL-3B      & 72.5 & 27.3 & 36.6 & 37.7 & 49.7 & +200 / $-$53 (net +147) \\
		Qwen2.5-VL-7B      & 81.7 & 38.5 & 53.1 & 46.9 & 64.6 & +269 / $-$38 (net +231) \\
		UI-TARS-1.5-7B     & 79.4 & 47.7 & 53.4 & 60.0 & 66.7 & +139 / $-$48 (net +91) \\
		UI-Venus-Ground-7B & 82.2 & 56.9 & 60.3 & 69.2 & 72.8 & +103 / $-$49 (net +54) \\
		Qwen3-VL-32B       & \textbf{86.5} & \textbf{65.2} & \textbf{70.5} & \textbf{75.3} & \textbf{81.3} & +113 / $-$29 (net +84) \\
		\bottomrule
	\end{tabular}
	\caption{\textbf{Conditional in-crop accuracy (\%) on ScreenSpot-Pro across five frozen backbones.} \emph{Cond.} columns evaluate on the probe-hit subset (targets enclosed by Pass~1) and do not represent oracle upper bounds. \emph{Recovered / degraded} counts instances converted from a Pass-2 miss to a Pass-3 hit versus a Pass-2 hit to a Pass-3 miss across all 1{,}581 samples. Bold denotes the best result per column.}
	\label{tab:oracle_all}
\end{table}

\section{Architectural Comparison with Tool-Calling Zoom Pipelines}
\label{app:tool_agents}

\Cref{tab:tool_comp} contrasts Fovea's internal hidden-state readout against external tool-calling and multi-agent zoom pipelines \citep{deepeyes,foveatedreasoning,megagui}. Because external agent systems often combine frontier cloud APIs with multi-stage verification to maximize accuracy (e.g., MEGA-GUI \citep{megagui}, whose authors note that their reported prototype timing reflects sequential client-server API calls rather than intrinsic algorithmic cost), direct cross-paper wall-clock numbers are not apples-to-apples; \cref{tab:efficiency} instead isolates the Pass-1 decode penalty on identical local hardware (2.940\,s generative two-pass vs.\ 1.971\,s decode-free fast tier). Architecturally, tool-calling pipelines work with black-box APIs, whereas Fovea requires white-box hidden-state access in exchange for zero Pass-1 decode steps and stateless single-image calls.

\begin{table}[!htbp]
	\centering
	\small
	\setlength{\tabcolsep}{8pt}
	\begin{tabular}{lcc}
		\toprule
		Dimension & Tool-calling / multi-turn zoom & Fovea (ours) \\
		\midrule
		Coarse proposal medium & Discrete text tokens / API tool call & Continuous prefill hidden state \\
		Pass-1 decode overhead & Full autoregressive generation & Zero decode steps (<1\,ms MLP probe) \\
		Cross-pass context & Stateful history or modular handoff & Stateless single-image calls \\
		Inter-view attention & Shared context (if stateful) & Isolated per pass \\
		Model access requirement & Black-box API compatible & White-box hidden-state access \\
		\bottomrule
	\end{tabular}
	\caption{\textbf{Qualitative architectural comparison between tool-calling zoom pipelines and Fovea.} Controlled same-backbone latency measurements isolating Pass-1 decoding appear in \cref{tab:efficiency}.}
	\label{tab:tool_comp}
\end{table}

\section{Third-Pass Variants: Economy Tier and Gating}
\label{app:pass3-variants}

When Pass-3 visual tokens must be constrained, shrinking the micro-zoom window outperforms per-sample gating. An $f{=}0.10$ economy tier keeps all three passes active with a tighter window, reaching 50.5\% ScreenSpot-Pro accuracy ($-$2.6\,pp vs.\ $f{=}0.15$) at 631 mean Pass-3 tokens versus 1{,}384 (52 Pass-3 tokens per +1\,pp gain vs.\ 95 for $f{=}0.15$). By contrast, gating Pass~3 per sample on predicted size or uncertainty is dominated across all synthesized thresholds: the best size gate reaches 50.1\% at 803 mean Pass-3 tokens, trailing the $f{=}0.10$ economy tier on both accuracy and cost. Although an oracle gate reaches 55.5\% while triggering on only 17\% of instances, neither uncertainty nor predicted size isolates that subset, and size gating consistently outperforms confidence gating.

\section{Negative Results}
\label{app:negative}

Below we summarize seven explored directions that failed to improve accuracy-cost trade-offs and remain excluded from Fovea. Unless noted otherwise, figures come from the 250-sample ScreenSpot-Pro exploratory subset (\cref{sec:setup}) or earlier pipeline iterations and are compared strictly within each experiment:
\begin{itemize}[noitemsep, topsep=1pt, parsep=0pt, partopsep=0pt]
	\item \textbf{Cross-pass KV-cache reuse.} Reusing glance KV states in Pass~2 trailed re-encoding a compact 512-token global thumbnail alongside the crop (21.6\% vs.\ 26.4\% on the exploratory subset), and both were superseded by stateless independent calls (\cref{sec:fusion}).
	\item \textbf{Lightly fine-tuning the backbone.} Four SFT variants spanning coordinate-format alignment to full-parameter tuning on 10k-scale data left grounding recall indistinguishable from the frozen checkpoint, supporting our choice to read existing representations instead.
	\item \textbf{Confidence-adaptive crop sizing.} Selecting Pass-2 crop fractions per sample from $\hat{\sigma}_{xy}$ scored 36.4--36.5\%, trailing a fixed fraction's 37.1\%; per-sample crop preference behaves largely like decoding noise below a 45.5\% two-call oracle ceiling.
	\item \textbf{Adaptive re-centering for glance misses.} Re-centering a wide third crop on Pass~2's click failed to rescue glance misses (recovering recall to at most 81.2\%, or +2.2\,pp projected end-to-end) because erroneous Pass-2 clicks on unenclosed targets rarely point toward the true target.
	\item \textbf{Multi-arm crop consensus.} Running two crop scales and selecting by agreement yielded only +0.4\,pp at 2.2$\times$ compute; when two scales disagree, both predictions are typically wrong (13\% hit rate vs.\ 60\% when aligned).
	\item \textbf{Hand-crafted zoom triggers.} A classifier trained over hand-crafted spatial spread features merely matched a static resolution threshold, motivating our direct evaluation of probe-output routers in \cref{app:routing}.
	\item \textbf{Per-sample Pass-3 gating.} Gating Pass~3 on probe outputs is strictly dominated by shrinking the Pass-3 frame to $f{=}0.10$, as detailed in \cref{app:pass3-variants}.
\end{itemize}

\section{Reproducibility Details}
\label{app:repro}

\paragraph{Evaluation invariants.}
Qwen2.5-VL arms use guided click prompts (with prefix guide forcing enabled), whereas specialist checkpoints follow their official prompts (UI-TARS-1.5-7B point actions; UI-Venus-Ground-7B bounding-box centers under its official 2.0M--4.8M-px budget, retaining the 2.0M-px floor on cascade crops). All runs use greedy decoding under each model's shipped generation configuration (including the 1.05 Qwen repetition penalty), smart-resize with patch factor 28 (32 for Qwen3-VL-32B), fixed seed-0 benchmark ordering, and native-resolution spatial scoring (boundary-inclusive point-in-box across benchmarks and exact point-in-polygon on OSWorld-G's 40 polygon instances; online evaluation logs approximate polygons via bounding boxes, which induces zero flips across all Qwen2.5-VL-7B arms and one single-pass flip on Qwen3-VL-32B, corrected to 63.7\% in \cref{tab:q3vl}). On OSWorld-G, guide forcing eliminates parse failures and lifts our Qwen2.5-VL-7B single-pass baseline from 31.7\% (matching the official 31.4\% report; \citealp{jedi}) to 35.6\%; all baseline and cascade arms are evaluated under this identical prompting and scoring protocol.

\paragraph{Statistical testing.}
We evaluate significance against the single-pass baseline using two-sided exact paired McNemar binomial tests. Accuracy-tier $p$-values are $3.4\times10^{-75}$ on ScreenSpot-Pro, $1.3\times10^{-6}$ on OSWorld-G, and $2.9\times10^{-77}$ on UI-Vision; fast-tier $p$-values are $8.7\times10^{-17}$, $0.85$, and $1.0\times10^{-8}$, respectively. Three independent end-to-end probe-seed replications of the accuracy tier yield $52.8\pm0.4\%$ on ScreenSpot-Pro.

\paragraph{Latency and cost accounting.}
Wall-clock latency arms are interleaved per instance over a 160-instance ScreenSpot-Pro subset (after 8 warmup samples) on exclusive A800 GPUs, timed via \texttt{time.perf\_counter()} with \texttt{torch.cuda.synchronize()} around CPU cropping, Lanczos upscaling, image preprocessing, probe forward pass, and VLM inference; dual-card replications agree within 1.7\%. Analytical visual-token and TFLOP counts (1 multiply-add = 2 FLOPs across ViT, prefill, KV-cached decode, and 7.9\,MFLOPs probe) agree with an independent implementation within $\pm 0.1$\,TF and with measured prefill timings within 1.4\%. Pass-1 analytical TFLOPs count only the trunk prefill and probe required by the method (excluding the unused language-model head); because the Qwen2.5-VL latency benchmark invokes the full conditional-generation forward wrapper, its reported wall-clock speedups are conservative lower bounds.

\paragraph{Probe training and readout positions.}
Probes follow \cref{sec:readout} and train for 30 epochs with AdamW \citep{loshchilov2019adamw} at learning rate $3\times10^{-4}$ and batch size 256 across three random seeds, deploying the checkpoint with lowest held-out NLL. Readout layers sit at 75\% depth: layer 21 of 28 (7B models), layer 27 of 36 (3B), and layer 48 of 64 (32B). Teacher-forced readout prefixes are \texttt{Action: click(point='} for UI-TARS-1.5-7B, \texttt{[} for UI-Venus-Ground-7B, and the tool-call prefix up to the opening coordinate bracket for Qwen3-VL-32B (evaluated at its official 12.8M-px recipe with patch factor 32 rather than its 16.8M-px processor ceiling). When onboarding new checkpoints, verifying EOS token wiring, KV-cache flags, and default sampling parameters prevents silent regressions.

\paragraph{Cascade implementation.}
Crop boxes are clamped inside screenshot boundaries, and Pass-3 3$\times$ Lanczos upscaling is capped by $B_2=3.2$M px (binding on under 5\% of instances). Rare Pass-2 parse failures fall back to the Pass-1 probe prediction (skipping Pass~3), and rare Pass-3 parse failures fall back to Pass-2 coordinates. Increasing $B_1$ to 2.0M px lifts ScreenSpot-Pro crop recall to 83.4\% and accuracy to 54.4\% at double the glance tokens, which we omit from deployment (\cref{sec:budget}).

\paragraph{Compute resources.}
All experiments run on one eight-GPU NVIDIA A800 (80\,GB) server. Single-GPU inference peaks near 10\,GB VRAM for 3B and 18\,GB for 7B models, while feature caching peaks near 20\,GB and represents the sole notable GPU-hour cost (1.5--3 hours per backbone).

\end{document}